\documentclass[letterpaper]{article} 
\usepackage{aaai2027}  
\usepackage[hyphens]{url}  
\usepackage{graphicx} 
\usepackage{natbib}  
\usepackage{caption} 
\usepackage{algorithm}
\usepackage{algorithmic}

\usepackage{newfloat}
\usepackage{listings}
\DeclareCaptionStyle{ruled}{labelfont=normalfont,labelsep=colon,strut=off} 
\floatstyle{ruled}
\newfloat{listing}{tb}{lst}{}
\floatname{listing}{Listing}

\usepackage{booktabs}

\usepackage{amsmath}
\usepackage{amssymb}
\usepackage{amsthm}
\usepackage{tikz}

\usepackage{ifthen}
\newboolean{shortver}
\setboolean{shortver}{false} 

\newtheorem{example}{Example}
\newtheorem{theorem}{Theorem}
\newtheorem{proposition}{Proposition}
\newtheorem{lemma}{Lemma}
\theoremstyle{definition}
\newtheorem{definition}[theorem]{Definition}
\newtheorem*{theoremrestated}{Theorem}

\newenvironment{axiom}
  {\small\begin{equation}}
  {\end{equation}}

\newenvironment{axiom*}
  {\small\begin{equation*}}
  {\end{equation*}}

\newcommand{\N}{\mathcal N}
\renewcommand{\P}{\mathcal P}
\newcommand{\W}{\mathcal W}
\newcommand{\Z}{\mathcal Z}
\newcommand{\true}{\textsc{True}}
\newcommand{\false}{\textsc{False}}
\newcommand{\ran}{\rangle}
\newcommand{\lan}{\langle}
\newcommand{\lang}{\mathcal{E}\mathcal{S}}
\newcommand{\clang}{\mathcal{C}\mathcal{E}\mathcal{S}}
\DeclareMathAlphabet{\mathitbf}{OML}{cmm}{b}{it}
\newcommand{\know}{\mathitbf{K}}
\newcommand{\oknow}{\mathitbf{O}}
\newcommand{\res}{\mathit{RES}}
\newcommand{\knowif}{\mathitbf{K}\mathit{\mathbf{If}}}

\newcommand{\exec}{\mathit{exec}}

\newcommand{\reg}{\mathfrak{R}}

\newcommand{\poss}{\mathit{Poss}}

\newcommand{\all}{\forall}

\newcommand{\pickup}{\mathit{pickup}}
\newcommand{\drop}{\mathit{drop}}
\newcommand{\quench}{\mathit{quench}}

\newcommand{\Holding}{\mathit{Holding}}
\newcommand{\Broken}{\mathit{Broken}}
\newcommand{\Fragile}{\mathit{Fragile}}
\newcommand{\Metal}{\mathit{Metal}}
\newcommand{\isMetal}{\mathit{isMetal}}

\newcommand{\cause}{\mathit{Cause}}
\newcommand{\causedir}{\mathit{CauseDir}}

\title{An Epistemic First-Order Modal Logic for Actual Causality}

\author{Daxin Liu\textsuperscript{\rm 1},
Shakil M. Khan \textsuperscript{\rm 2},
Vaishak Belle \textsuperscript{\rm 3},
Yves Lesp\'erance \textsuperscript{\rm 4}
}
\affiliations{
    \textsuperscript{\rm 1} State Key Laboratory for Novel Software Technology, Nanjing University, Nanjing, Jiangsu, China\\
    \textsuperscript{\rm 2}Department of Computer Science, University of Regina, Regina, Saskatchewan, Canada\\
    \textsuperscript{\rm 3}School of Informatics, The University of Edinburgh, Edinburgh, Scotland, UK\\
    \textsuperscript{\rm 4} Department of EECS, York University, Toronto, Ontario, Canada\\
    daxin.liu@nju.edu.cn, shakil.khan@uregina.ca, vbelle@ed.ac.uk, lesperan@eecs.yorku.ca
}

\begin{document}

\maketitle

\begin{abstract}
We introduce an epistemic first-order modal logic for reasoning about actual causality. Unlike previous attempts that involved second-order logical constructions in the language, our approach builds on the first-order modal logic ES. This allows for a significantly simpler account of knowledge and causality in dynamic contexts. We build on the definitions of actual causality from previous work while demonstrating that regression operators can be defined for our causal modality. Significantly, we show that reasoning about causal and epistemic modalities reduces to first-order reasoning without the need for second-order axioms and complex arguments based on Craig's Interpolation Lemma. Our formalism enables AI agents to epistemically reason about narratives, hypotheticals, and causation, crucial for anticipating and preventing harmful outcomes in responsible AI systems.
\end{abstract}


\ifthenelse{\boolean{shortver}}{
\begin{links}
    \link{Extended version}{https://aaai.org/example/extended-version}
\end{links}
}{
\begin{links}
    \link{Original version}{}
   \newline Extended version of the same titled paper at AAAI 2027.
\end{links}
}

\section{Introduction}

Causality \cite{pearl2009causality} plays a central role in artificial intelligence by determining how an agent understands its observations. The topic has evolved across different sub-communities: knowledge representation, machine learning, and philosophy. Generally, we distinguish between type/general causality (e.g., does smoking cause cancer) and actual causality (e.g., whether the harm to the victim was carried out by the perpetrator or an accidental fire in the victim's home). Actual causation remains contentious due to competing formalisms. 
Historical discussions of actual causation trace back to Hume \shortcite{hume1748}, who offered a regularity characterization followed by a ``but-for'' formulation. Lewis \shortcite{lewis1973causation,lewis1973counterfactuals} subsequently brought the counterfactual conception to the centre of modern theories of causation, developing a systematic account based on possible-world semantics. This counterfactual tradition was later formalized through structural equation models, notably in the Halpern-Pearl (HP) account \shortcite{halpern2016actual}.

While structural equation models offer an attractive framework, their simplicity makes domain modeling challenging. Structural causal models lack the expressiveness needed to capture complex relationships essential for causal reasoning. These models are limited to representing facts as value assignments to random variables, similar to propositional logic. This makes it difficult to model dynamic situations involving objects, relationships, and time, areas where propositional logic also struggles, as argued by Hopkins and Pearl \shortcite{hopkins2007causality}. In fact, the but-for account already suffers from the problem of \emph{preemption}. Saying ``an event A caused an outcome B'' is like saying ``if A had not been, then B would never have existed'', but of course, B could still have been made true even if A was absent. 
To address this, Halpern-Pearl considered counterfactuals w.r.t. a subset of contingencies, but which contingencies should be considered is not clear. Moreover, they allow interventions to assign contingency variables values that override what their structural equations would otherwise determine under the counterfactual change. Hall \shortcite{hall2007structural} pointed out that the analysis of actual causation using such non-actual worlds where the causal relations themselves do not hold is counterintuitive (Hitchcock \shortcite{hitchcock2001intransitivity} calls the resulting selective propagations “explicitly nonforetracking counterfactuals”).

All of this has led to alternative approaches. Amongst others, the account by Batusov and Soutchanski \shortcite{batusov2018situation} (BS) lifts the work by Hopkins and Pearl \shortcite{hopkins2007causality}. That is, although Hopkins and Pearl attempt to define a causal model based on the situation calculus, they do not define ``actual cause''. In contrast, BS provides a definition of ``achievement cause'' which, given a history of actions and an outcome, uses regression to identify the sequence that leads to this event being true.  Given the expressiveness of the situation calculus, this turns out to be one of the most promising accounts of actual causality in a first-order (FO) logic.

But as is typical in (non-epistemic) accounts of the situation calculus, BS does not distinguish between what is true in the real world and what the agent actually knows. 
Yet, in practice, it becomes critical to clearly state what the agent knows before they can determine the causes for an event, since the identification of causes depends on the agent’s epistemic state rather than on objective truth alone. E.g., a robot might attribute the breaking of a bottle to her dropping action if the bottle was known to be fragile; if it was known to be non-fragile, the cause may instead be her subsequent action of shooting at the bottle. In the absence of knowledge about the bottle’s fragility, the robot may even be unsure about the actual cause. To address some of this, Khan and Lesp\'{e}rance \shortcite{khan2021knowing} (KL) attempted to recreate the BS definition of actual causes in the epistemic situation calculus by Scherl and Levesque \shortcite{ScherlL03}. To date, this remains the only work to formalize the \emph{dynamics} of causal knowledge. The model for the epistemic situation by Scherl and Levesque defines an epistemic accessibility relation between situations as a special predicate. Thus, knowledge can simply be defined as an abbreviation, standing for truth in all accessible situations. As a formalism, it can be made to behave like the logic K45.

However, since it is not a modality in the usual sense, the semantics of knowledge is not based on a Kripke structure over possible worlds. Thus, situations and possible worlds are reified in the language, substitutional interpretations of FO quantifiers do not apply, and, as a result, reasoning about nested beliefs or meta-theoretic properties becomes extremely involved \cite{lakemeyer2005semantics,lakemeyer2011semantics}. E.g., producing proofs for formulas involving knowledge and disjunctions can require intricate arguments using Craig's interpolation lemma. Besides, KL needs to further introduce formulas as FO terms when defining actual cause in the context of knowledge. This involves a tedious second-order (SO) formula that makes formal proofs difficult and even informal arguments challenging (See Def. 4.4 in \cite{khan2021knowing}).
Thus, although using the standard situation calculus (resting on Tarskian semantics) can seem attractive for automated reasoning, from a practical point of view, the final product is very involved, with macro-expressions, reified terms, and arguments based on SO logic.

As a remedy of Scherl and Levesque's work, Lakemeyer and Levesque \shortcite{lakemeyer2011semantics} proposed a modal logic called $\lang$. The key idea is that situation terms are no longer part of the language; rather, like in dynamic logic, the history can be tacked on to formulas as a modal operator. This allows us to talk about truths and knowledge after a sequence of actions, and an epistemic state is simply a set of possible worlds, which admits straightforward analysis in proving properties of knowledge.

In this paper, based on $\lang$ (Sec.~\ref{sec:es}),  we propose a novel modal logic called $\clang$ that incorporates KL's idea of actual causation (Sec.~\ref{sec:ces}), where causality is treated as yet another modal operator. By virtue of this, $\clang$ can capture interesting causal phenomena involving both the world state and the agent's epistemic attitude.
Besides, such a modal account facilitates an in-depth analysis of properties of cause (Sec.~\ref{sec:properties}), e.g., properties about its interaction with effects, conjunctions, and quantifying-in \cite{Kaplan1968}, which is difficult to even articulate within a non-modal context. To the best of our knowledge, no existing account supports such an analysis.
Finally, we show how reasoning about dynamic knowledge and causation in $\clang$ reduces to FO reasoning by the representation theorem 
and a novel form of regression
(Sec.~\ref{sec:regression}).

\section{The Logic $\lang$ } 
\label{sec:es}
The logic $\lang$ \cite{lakemeyer2005semantics} is a modal variant of the epistemic situation calculus. It features a fixed countable domain called \emph{standard names} $\N$, which amounts to having an infinite \emph{domain closure assumption} together with the \emph{unique name assumption}. 

\paragraph{Syntax} There are terms of sort \emph{object} and \emph{action}. Variables of sort object are denoted by symbols $x, y, \ldots,$ and of sort action by $a$. For standard names, we have $\N =\N_A \cup \N_O$ where $\N_A$ and $\N_O$ are countably infinite sets of action and object standard names. Standard names are \emph{rigid designators} with fixed meanings. Object standard names (including natural numbers) syntactically look like constants; action standard names are of the form $A(\vec{n})$ where $A$ is an action function symbol and $\vec{n}$ are object standard names. Terms include standard names, variables, or their combinations, like $\pickup(x)$. \emph{Ground terms} are terms without variables. A term or formula is \emph{primitive} if its parameters are standard names.

Formulas are built using fluent predicate symbols, =, and connectives $\land, \neg, \forall$. \footnote{
We can use predicates ``$\ge$, $\le,>,<$'' over numbers to construct formulas by assuming they are special fluents whose interpretations are fixed and standard.}
For simplicity, we do not include fluent functions, and we use $\vee, \supset, \equiv$ as abbreviations. Formulas can also be constructed by modal operators $[\cdot],\Box$, $\know$, $\oknow$. $[t_a]\phi$ and $\Box\phi$ are read as ``$\phi$ holds after action $t_a$'' and ``$\phi$ holds after any action sequence'', respectively. $\know \phi$ is read as ``$\phi$ is known'' (by the agent) while $\oknow \phi$ is read as ``all that is known by the agent is $\phi$''. The notion of only knowing $\oknow$ allows us to precisely characterize what is known by the agent. We use $\knowif \phi$ as an abbreviation for $\know \phi \vee \know \neg \phi$ and read it as ``the agent knows if $\phi$ holds or not''.

For sequence $z = a_1 \cdots a_k \in \N^*_A$, we write $[z] \phi$ to mean $[a_1]\ldots[a_k]\phi$. $\lang$ includes two special fluents $\poss(a)$, $SF(a)$ to express that executing action $a$ is possible and sensing outcome $a$ is possible, respectively. A formula is called a \emph{sentence} if it mentions no free variables. A formula is called \emph{static} if it mentions no $[\cdot]$ and $\Box$. A formula is called \emph{objective} if it mentions no $\know$ and $\oknow$. A formula is called \emph{subjective} if it mentions no fluents, $\Box$, $[\cdot]$ outside $\know$ or $\oknow$. Intuitively, a formula is static/objective/subjective means that its truth is independent of the action history/epistemic state/physical world, respectively. A formula is called \emph{bounded} if it mentions no $\Box$. A formula is \emph{basic} if it mentions no $\oknow$. $\phi^x_n$ stands for the formula obtained from $\phi$ by replacing free variable $x$ with standard name $n$.

\paragraph{Semantics}
The semantics is given in terms of possible worlds, and a \emph{world} $w$ determines what holds initially and after any action histories. Formally, a world $w$ is a mapping $w: \P_F \times \Z \mapsto \{0,1\}$ where $\P_F$ is the set of all primitive formulas, i.e. formulas of the form $F(n_1,\ldots n_k)$ ($F$ is a $k$-ary fluent and $n_i$ are standard names), and $\Z = \N^*_A$ the set of possible \emph{action histories} (including the empty one $\lan \ran$).

Let $\W$ be the set of all worlds. To interpret what is known after a sequence of actions has taken place, we define $w \sim_{z} w'$ (roughly: sensing actions in $z$ have identical possibility between $w$ and $w'$) inductively by the following
	\begin{itemize}
		\item if \( z=\langle\rangle, \) \( w' \sim_ {z} w \) for every \( w' \in \W\); and
		 \item \( w'\sim_ {z\cdot a} w \) iff \( w'\sim_ {z} w \), \( w'[\poss(a),z]=1\)
         and \( w'[SF(a),z] = w[SF(a),z]. \) 
	\end{itemize}

Now, the agent's \emph{epistemic state} $e$ is modeled by a set of possible worlds in $\W$, i.e, the agent considers all worlds in $e$ to be possible. We are ready to give the truth about sentences.

\begin{definition}[Truth of Sentences] 
\label{def:truthobj}
Given a world $w \in \W$, an epistemic state $e$, and a sentence $\psi$, we define $e, w \models \psi$ as $e, w,\lan \ran \models \psi$, where for any $z \in \Z$, $t_a \in \N_A$:
\begin{itemize}
    \item $e,w,z \models F(n_1,\ldots,n_k)$ iff $w[F(n_1,\ldots, n_k),z]=1$;

    \item $e,w,z \models n_1=n_2$ iff $n_1$ and $n_2$ are identical;

    \item $e,w,z \models \neg \psi$ iff $e,w,z \nvDash \psi$;
    
    \item $e,w,z \models \psi_1 \land \psi_2$ iff $e,w,z \models \psi_1$ and $e,w,z \models \psi_2$;

    \item $e,w,z \models \forall x. \psi$ iff $e,w,z \models \psi^x_n$ for all $n$ in sort of $x$;

    \item $e,w,z \models [t_a] \psi$ iff $e,w,z\cdot t_a \models \psi$;

    \item $e,w,z \models \Box \psi$ iff $e,w,z\cdot z' \models \psi$ for all $z' \in \Z$;

    \item $e, w,z \models \know \psi$ iff $\forall w' \sim_z w$, $w' \in e \Rightarrow $ $e,w',z \models \psi$;

    \item $e, w,z \models \oknow \psi$ iff $\forall w' \sim_z w$, $w' \in e \Leftrightarrow e,w',z \models \psi$;
\end{itemize}
\end{definition}

When $\psi$ is subjective, we can leave out the $w$, and write $e \models \psi$. Similarly, if $\psi$ is objective, we can write $w \models \psi$ instead of $e,w \models \psi$. We say a formula $\psi$ is \emph{satisfiable} if there exists $e,w$ s.t. $e,w \models \psi$ and \emph{valid} if for all $e,w$, it holds $e,w \models \psi$.  \emph{Logical entailment} is defined as usual, i.e. $\Sigma \models \psi$ if for all $e,w$ s.t. $e,w \models \Sigma$, $e,w \models \psi$.

\paragraph{Basic Action Theory} To express the dynamics of a domain, $\lang$ uses \emph{basic action theories} (BAT) which include:
\begin{itemize}
    \item $\Sigma_0$: the initial state axioms, which is a finite set of static sentences describing what holds initially;

    \item $\Sigma_{ap}$: the action preconditions axioms of the form $\Box \poss(a) \equiv \pi$ describing the preconditions for actions to be executable;

   \item $\Sigma_{sf}$: the sensing preconditions axioms of the form $\Box SF(a) \equiv \phi$ describing the preconditions for sensing outcomes;

    \item $\Sigma_{post}$: the successor state axioms (SSAs), one for each fluent of the form $\Box [a] F(\vec{x}) \equiv \gamma_F$, describing how actions change the truth of fluent $F$, incorporating Reiter's solution \cite{reiter2001knowledge} to the frame problem.     
\end{itemize}

We lump these axioms as $\Sigma$, i.e.  $\Sigma= \Sigma_0 \cup \Sigma_{ap} \cup \Sigma_{sf} \cup \Sigma_{post}$. The agent's epistemic \emph{knowledge base} (KB) is specified by only knowing a basic action theory $\Sigma'$, i.e. $\oknow(\Sigma')$.  

\begin{example}
\label{example:blockdomain}
    Consider a blocks world domain, involving picking up, dropping, and quenching blocks (rapidly cooling to very low temperatures so that they become fragile \cite{khan2021knowing}). The action of picking up is possible if the robot does not hold anything, and dropping a block is only possible when it is already holding it. Quenching is always possible. So, a $\Sigma_{ap}$ could be \footnote{Free variables are implicitly universally quantified from the outside. The $\Box$ modality has lower syntactic precedence than the connectives,
and $[\cdot]$ has the highest priority.}
\begin{axiom}
\begin{aligned}
\Box \poss&(a) \equiv ( a = \pickup(x) \land \neg \exists y. \Holding(y))  \\
\vee &
(a = \drop(x) \land \Holding(x)) \\
\vee & a = \quench(x).
\end{aligned}
\end{axiom}

\noindent And after the sensing $\isMetal(x)$ action, the agent is informed that $x$ is metal, i.e., $\Metal(x)$ ($\Sigma_{sf}$):
\begin{axiom*}
    \begin{aligned}
 &\Box SF(a) \equiv a = \isMetal(x) \land \Metal(x) \vee a \neq \isMetal(x)
\end{aligned}
\end{axiom*}
Suppose further that $\Holding$ might be affected by the actions $\pickup$ and $\drop$ in the usual way. 
Dropping a fragile object causes it to break. Quenching an object makes it fragile. The property $\Metal$ does not change, i.e., $\Metal$ is a non-fluent predicate. These can be captured by the following successor state axioms $\Sigma_{post}$:
\begin{axiom*}
    \begin{aligned}
 &\Box [a]\Holding(x)\equiv a = \pickup(x)  \\&\qquad\qquad\qquad\qquad \vee a\neq \drop(x) \land \Holding(x)\\
& \Box [a] \Broken(x)  \equiv a=\drop(x) \land \Fragile(x) \\
&\qquad\qquad\qquad\qquad \vee \Broken(x)\\
& \Box [a] \Fragile(x)  \equiv a= \quench(x) \vee \Fragile(x) \\
& \Box[a] \Metal(x) \equiv \Metal(x)
\end{aligned}
\end{axiom*}

Suppose that initially, the robot is holding block $B_1$, nothing is fragile and broken, i.e., we have:
\begin{axiom*} 
\Sigma_0=
\left\{
\begin{array}{l}
\all x. \Holding(x) \equiv  x =  B_1,\\
\all x. \neg \Broken(x),\\
\all x. \neg \Fragile(x),\\
\Metal(B_1)
\end{array}
\right\}, 
\end{axiom*}
 Let $\Sigma = \Sigma_0 \cup \Sigma_{ap} \cup \Sigma_{sf} \cup \Sigma_{post}$. Assuming further that the agent's KB is as $\oknow(\Sigma')$ with $\Sigma' = (\Sigma\backslash \Sigma_0) \cup \Sigma'_0$ and
\begin{axiom*}
\Sigma'_0=
\left\{
\begin{array}{l}
\all x. \Holding(x) \equiv x =  B_1,\\
\all x. \neg \Broken(x),\\
\all x. \Metal(x) \supset \neg \Fragile(x)
\end{array}
\right\}. 
\end{axiom*}
Namely, besides the universal laws $\Sigma_{ap} \cup \Sigma_{sf} \cup \Sigma_{post}$, the agent only knows that she is holding $B_1$, nothing is broken, all metal objects are not fragile. Then, $\Sigma \land \oknow(\Sigma')$  entails: \\(1) $[\drop(B_1)] \neg\Holding(B_1)$; (2) $\neg \knowif \Fragile(B_1)$; (3) $[\isMetal(B_1)] \know (\Metal(B_1) \land \neg \Fragile(B_1))$; and (4) $[\isMetal(B_1)] \know\know \know \neg \Fragile(B_1)$.





\end{example}
     
\section{$\clang$ = Causality + $\lang$}
\label{sec:ces}

In this section, we introduce the logic $\clang$, a modal variant of BS and KL's account of \emph{actual achievement cause} based on $\lang$. We show that our account can fully capture their 
notions of \emph{causes} and \emph{knowledge of causes} without the use of macro-expressions, reified terms, and second-order arguments.

First, we expand the syntax of $\lang$ to incorporate two modalities $\cause(a,t)\phi$ and $\causedir(a,t)\phi$. They can be combined with the action modalities to obtain formulas of the form $[z]\cause(a,t)\phi$ and $[z]\causedir(a,t)\phi$, which are intuitively read as: after action sequence $z$, the action $a$ executed after time-stamp $t$ in $z$ is a cause of $\phi$ and a direct cause of $\phi$, respectively. A timestamp in a sequence refers to the index. E.g., let $z = \quench(B_1) \cdot \drop(B_1)$, then 
\begin{itemize}
    \item { $[z]\causedir(\drop(B_1),1) \Broken(B_1)$},

    \item { $[z]\cause(\quench(B_1),0) \Broken(B_1)$},
    \item  { $[\isMetal(B_1)]\causedir(\isMetal(B_1),0)\know(\Metal(B_1))$}
\end{itemize}
are read as: 
\begin{itemize}
     \item  after the action sequence $z=\quench(B_1)\cdot\drop(B_1)$, action $\drop(B_1)$ executed after time-stamp $1$ is the \emph{direct cause} of $\Broken(B_1)$;

    \item after the action sequence $z=\quench(B_1)\cdot\drop(B_1)$,  action $\quench(B_1)$ executed after time-stamp $0$ of the sequence is a cause of $\Broken(B_1)$;
   
    \item after the sensing $\isMetal(B_1)$, the 
    action $\isMetal(B_1)$ executed after time-stamp 0 is the cause of the robot's knowing $\Metal(B_1)$.
\end{itemize}

Formulas with $\causedir$ or $\cause$ are \emph{causal} formulas and others as \emph{non-causal} formulas. 

For a sequence $z= a_1\cdot a_2\cdots a_n$, we denote the prefix sequence of $z$ up to time-stamp $t$ by $z_t$, where $1\le t\le n$, namely, $z_t= a_1\cdot a_2\cdots a_t$, we denote the length of $z$ by $|z|$ and stipulate $|\lan \ran| = 0$. We also want to express the executability of an action sequence, which is defined inductively as:
(1) $\exec(a \cdot z) := \poss(a) \land [a]\exec(z)$; (2) and $\exec(\lan \ran) := \true$.

Let $z(t)$ denote the $t$-th ground action in $z \in \Z$. Now the semantics of $\clang$ for non-causal formulas is identical with $\lang$. Besides, we have that
\begin{definition}[Truth of Cause] 
\label{def:casue}
Given an epistemic state $e$, a world $w \in \W$ 
and an action sequence $z \in \Z$, supposing $a\in \N_A$ and $t \in \mathbb{N}$, we define truth of $\causedir$ as
:
\begin{itemize}
    \item $e,w,z \models \causedir(a,t)\phi$ iff
        \begin{enumerate}
            \item[1.] $t < |z|$ and $z(t+1), a$ are identical;
            \item[2.]  $e,w, \lan \ran \models \exec(z)$;
            \item[3.] $e,w,z_t \models \neg \phi \land[a]\phi$;
            \item[4.] $e,w,z_i \models \phi$ for all $t<i\le |z|$.
        \end{enumerate} 
\end{itemize}

Items 1 \& 2 ensure that $a$ has to be in $z$  and $z$ is executable,  while the rest capture the BS's perspective of direct cause, namely, for action $a$ executed after time-stamp $t$ of $z$ to be a direct cause of $\phi$, it has to change the truth of $\phi$ from $\false$ to $\true$ therein and $\phi$ must hold since then. According to Def.~\ref{def:casue}, if two actions $a$ in a sequence cause $\phi$, but some action in between cancels $\phi$, the last $a$ is a direct cause.

Besides, the truth of $\cause$ is given as: 
\begin{itemize}
    \item $e, w,z \models \cause(a,t)\phi$ iff
        \begin{enumerate}
            \item[1.] $e, w,z \models \causedir(a,t)\phi$ or
            \item[2.] $\exists a',t'$ s.t. $e, w,z \models \causedir(a',t')\phi$ and \\$e, w,z_{t'} \models\cause(a,t)(\poss(a') \land [a']\phi)$.
        \end{enumerate} 
\end{itemize}
Namely, action $a$ executed after time-stamp $t$ of the sequence $z$ is a cause of $\phi$ if and only if it is a direct cause (item 1); or it is a cause of the executability of the direct cause $a'$ of $\phi$ executed at some time-stamp $t'$ and 
$\phi$ holds after the direct cause $a'$ (item 2).
\end{definition}

Satisfiability, validity, and logical entailment are defined the same as in $\lang$. We remark that the above modal definitions of cause are first-order and direct; this is in comparison with KL’s definitions of causes which required macro-expressions, reified terms, and second-order quantification. To appreciate the appeal of the account, let us look at the blocks world domain in Example ~\ref{example:blockdomain} again.

\begin{example}[Achievement Causes]
\label{example:achievementcauses}
In Example~\ref{example:blockdomain}, consider the action sequence $z = \drop(B_1) \cdot \quench(B_1) \cdot \quench(B_2) \cdot \pickup(B_1) \cdot \drop(B_1)$; it is not hard to check that $\Sigma \models \exec(z) \land [z] \Broken(B_1)$. Moreover, we have that 

\begin{itemize}
    \item $\Sigma \models [z] \causedir(\drop(B_1),4) \Broken(B_1)$
    \item $\Sigma \models [z] \cause(\pickup(B_1),3) \Broken(B_1)$

    \item $\Sigma \models [z] \neg \cause(\quench(B_2),2) \Broken(B_1)$

    \item $\Sigma \models [z] \cause(\quench(B_1),1) \Broken(B_1)$

    \item $\Sigma \models [z]  \cause(\drop(B_1),0) \Broken(B_1)$
\end{itemize}
That is, action $\drop(B_1)$ executed after time-stamp 4 is a direct cause of $\Broken(B_1)$ since $\Broken(B_1)$ always holds in $z$ after it;  action $\pickup(B_1)$ executed after time-stamp 3 is a cause of $\Broken(B_1)$ as it enables the direct causal action $\drop(B_1)$ following it; action $\quench(B_2)$ is not a cause while the other two actions $\quench(B_1)$ and $\drop(B_1)$ after time-stamp 1 and 0 are causes; this is because $\quench(B_1)$ after time-stamp 1 makes $B_1$ fragile and indirectly cause the action $\drop(B_1)$ executed after time-stamp 4 being a direct cause; besides, the first $\drop(B_1)$ action enables the $\pickup(B_1)$ action which is an indirect cause, hence it is also an indirect cause. 
\end{example}

The above example shows that our causal modalities indeed capture the actual achievement causes in the BS account: the set of action and time-stamp pairs that cause the effect in an action sequence context forms a \emph{causal chain}. This merit carries over to the knowledge of cause as well:

\begin{example}[Knowledge of Causes]
\label{example:knowcause}
Consider the KB $\oknow(\Sigma')$ in Example~\ref{example:blockdomain}, for the effect $\know\Broken(B_1)$ and the epistemic state $e$ such that $e \models \oknow(\Sigma')$, since 
$\oknow(\Sigma') \models \know \all x.\neg \Broken(x)$, $e \models \know \neg\Broken(B_1)$. It is not hard to check that $e \models \neg \know\Broken(B_1)$, i.e. initially the effect does not hold. Besides, since $e$ has no knowledge of $B_1$'s fragility, we have $e = e_1 \cup e_2$, where 
\begin{axiom*}
    \begin{aligned}
            &e_1 = \{ w \mid w \models \Sigma' \land \Fragile(B_1)\} \\
    &e_2 = \{ w \mid w \models \Sigma' \land \neg \Fragile(B_1)\}
    \end{aligned}
\end{axiom*}
\noindent For $z = \drop(B_1) \cdot \quench(B_1) \cdot \quench(B_2) \cdot \pickup(B_1) \cdot \drop(B_1)$ in Example~\ref{example:achievementcauses}, it is not hard to see that $e \models [z] \know \Broken(B_1)$. Nevertheless, 
the cause of $\Broken(B_1)$ under $z$ and worlds in $e$ might differ, depending on the fragility of $B_1$: in case $\Fragile(B_1)$ holds (i.e. worlds in $e_1$), action $\drop(B_1)$ after time-stamp 0 in $z$ is a direct cause of $\Broken(B_1)$; and in case $\neg \Fragile(B_1)$, as seen in the previous example, the cause would be $\drop(B_1)$ after time-stamp 4, $\pickup(B_1)$ after time-stamp 3, $\quench(B_1)$ after time-stamp 1 and $\drop(B_1)$ after time-stamp 0. Hence although both $e_1$ and $e_2$ satisfies $[z] \know \Broken(B_1)$, we have: 
\begin{axiom}
\label{eq:knowcasuee1}
\begin{aligned}
    &e_1 \models [z] \know( \cause(\drop(B_1),0)(\Broken(B_1)))    \\
    &e_1 \models [z] \know( \neg \cause(\quench(B_1),1)(\Broken(B_1)))    \\
    &    e_1 \models [z] \know( \neg \cause(\quench(B_2),2)(\Broken(B_1)))   \\ 
    &    e_1 \models [z] \know( \neg \cause(\pickup(B_1),3)(\Broken(B_1)))    \\
    &    e_1 \models [z] \know( \neg \cause(\drop(B_1),4)(\Broken(B_1)))  
\end{aligned}
\end{axiom}
and:
\begin{axiom}
\label{eq:knowcasuee2}
\begin{aligned}
    &e_2 \models [z] \know( \cause(\drop(B_1),0)(\Broken(B_1)))    \\
    &e_2 \models [z] \know( \cause(\quench(B_1),1)(\Broken(B_1)))    \\
    &e_2 \models [z] \know( \neg \cause(\quench(B_2),2)(\Broken(B_1)))   \\ 
    &e_2 \models [z] \know( \cause(\pickup(B_1),3)(\Broken(B_1)))    \\
    &e_2 \models [z] \know( \cause(\drop(B_1),4)(\Broken(B_1)))   
\end{aligned}
\end{axiom}
Hence, we have that:
\begin{axiom*}
    \begin{aligned}
            &e \models [z] \know( \cause(\drop(B_1),0)(\Broken(B_1)))    \\
    &e \models [z] \neg \knowif( \cause(\quench(B_1),1)(\Broken(B_1)))    \\
    &e \models [z] \know( \neg \cause(\quench(B_2),2)(\Broken(B_1)))   \\ 
    &e \models [z] \neg \knowif( \cause(\pickup(B_1),3)(\Broken(B_1)))    \\
    &e \models [z] \neg \knowif( \cause(\drop(B_1),4)(\Broken(B_1)))   
    \end{aligned}
\end{axiom*}
Namely, the agent knows $\drop(B_1)$ after time stamp 0 is a cause and $\quench(B_2)$ after time stamp 2 is not a cause; for the remaining actions, she is unsure if they are causes.

Now, consider the action sequence $z^+ = z \cdot \isMetal(B_1)$, namely, the sequence $z$ followed by a positive sensing action indicating that $B_1$ is made of metal. We have that 
\begin{axiom}
    \label{eq:knowcausee}
\begin{aligned}
    &e \models [z^+] \know( \cause(\drop(B_1),0)(\Broken(B_1)))   \\
    &e \models [z^+] \know( \cause(\quench(B_1),1)(\Broken(B_1)))    \\
    &e \models [z^+] \know( \neg \cause(\quench(B_2),2)(\Broken(B_1)))    \\ 
    &e \models [z^+] \know( \cause(\pickup(B_1),3)(\Broken(B_1)))    \\
    &e \models [z^+] \know( \cause(\drop(B_1),4)(\Broken(B_1))) 
\end{aligned}
\end{axiom}
That is, despite the agent's ignorance of the fragility of object $B_1$ initially, which makes the agent unsure about (after action sequence $z$) the causes of $\Broken(B_1)$, after the agent learns the initial non-fragility of $B_1$ by performing the sensing $\isMetal(B_1)$, she knows the exact causes of $\Broken(B_1)$.  This is because worlds in $e_1$ where $B_1$ is fragile are incompatible with the sequence $z^+$, in particular, the sensing $\isMetal(B_1)$, hence, the truth of knowledge after sequence $z^+$ is purely determined by worlds in $e_2$; hence, according to $\eqref{eq:knowcasuee2}$, \eqref{eq:knowcausee} holds.    
\end{example}

\section{Properties}
\label{sec:properties}

Here, we investigate properties of our notion of causes. Let $\phi,\psi$ be formulas, $a$ a ground action, and $t$ a number, we have that:
\begin{itemize}%

\item {\small $\nvDash \Box \cause(a,t)\phi \land (\phi \supset \psi) \supset \cause(a,t)\psi$}.

Namely, causality is not closed under the usual first-order rules of inference.

\item  Modal aggregation over conjunctions:
\begin{axiom*}
\models  \Box \cause(a,t)\phi \land \cause(a,t)\psi\supset \cause(a,t)(\phi \land \psi).
\end{axiom*}

That is, after any action sequence, if $a$ is executed after time-stamp $t$ is both a cause of $\phi$ and $\psi$, then $a$ is a cause of $\phi \land \psi$.

\item This generalizes to quantifying-in:
\begin{axiom*}
    \models  \Box \forall x \cause(a,t)\phi\supset \cause(a,t)(\forall x\phi).
\end{axiom*}

\item Yet, the other direction, i.e., modal distribution over conjunction, does not hold,
\begin{axiom*}
    \not \models \Box \cause(a,t)(\phi \land \psi) \supset \cause(a,t)\phi \land \cause(a,t)\psi.
\end{axiom*}

\end{itemize}

While we showed non-distributiveness over conjunction above, a weaker form of compositionality can be proven:
\begin{itemize}
    \item For all $z \in \Z$, 
\begin{axiom*}
    \begin{array}{rcl}
&&\models [z]\causedir
(a,t)(\phi \land \psi) \supset\\ 
&&\hspace{8 mm}[z](\causedir(a,t)\phi \land \causedir(a,t)\psi)\\
&&\hspace{8 mm}\vee
[z_t] \phi \land [z]\causedir(a,t)\psi \\
&&\hspace{8 mm}\vee
[z_t] \psi \land [z]\causedir(a,t)\phi 
    \end{array}
\end{axiom*}

The first disjunct considers the case where both $\phi$ and $\psi$ are simultaneously achieved by $a$, while the others consider resp. cases where $\phi$ or $\psi$ hold at time-stamp $t$.
\end{itemize}

We remark that modal aggregation and modal distribution over disjunctions do not hold. In fact, they do not hold even for the case of direct cause.
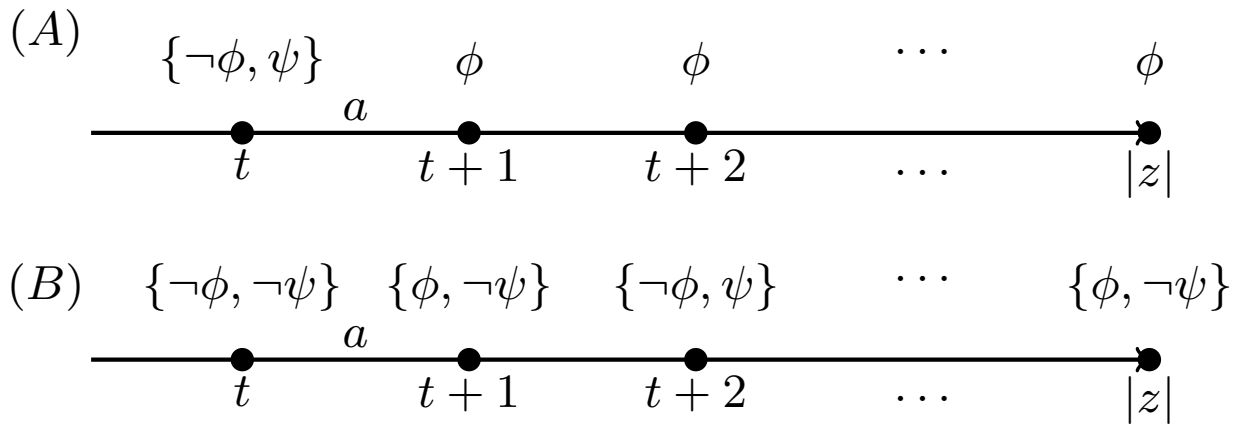
\begin{figure}
    \centering
\begin{tikzpicture}
\small
    \begin{scope} [xshift = -0.5cm]
  \node[circle,above=6pt] at (-0.3,0) {$(A)$};
    
  \draw[->, thick] (0,0) -- (7,0);
  \filldraw (1,0) circle (2pt) node[below] {$t$};
  \filldraw (2.5,0) circle (2pt) node[below] {$t+1$};

  \filldraw (4,0) circle (2pt) node[below] {$t+2$};

  \filldraw (7,0) circle (2pt) node[below] {$|z|$};

  \node[minimum size=6mm] (a) at (1.75,0.15) {$a$};

  \node[above=6pt] at (1,0) {$\{\neg\phi, \psi\}$};
  \node[above=6pt] at (2.5,0) {$\phi$};
  \node[above=6pt] at (4,0) {$\phi$};
  \node[above=6pt] at (5.5,-0.6) {$\ldots$};
  \node[above=6pt] at (5.5,0.2) {$\ldots$};
  \node[above=6pt] at (7,0) {$\phi$};
  \end{scope}

  \begin{scope}[xshift = -0.5cm, yshift=-1.5cm]  

  \draw[->, thick] (0,0) -- (7,0);
  \filldraw (1,0) circle (2pt) node[below] {$t$};
  \filldraw (2.5,0) circle (2pt) node[below] {$t+1$};
  \filldraw (4,0) circle (2pt) node[below] {$t+2$};
  \filldraw (7,0) circle (2pt) node[below] {$|z|$};

  \node[minimum size=6mm] (a) at (1.75,0.15) {$a$};
      \node[above=6pt] at (-0.3,0) {$(B)$};    
  \node[above=6pt] at (1,0) {$\{\neg\phi, \neg \psi\}$};
  \node[above=6pt] at (2.5,0) {$\{\phi,\neg \psi\}$};
  \node[above=6pt] at (4,0) {$\{\neg \phi, \psi\}$};
  \node[above=6pt] at (5.5,-0.6) {$\ldots$};
  \node[above=6pt] at (5.5,0.2) {$\ldots$};
  \node[above=6pt] at (7,0) {$\{\phi, \neg \psi\}$};
  \end{scope}
\end{tikzpicture}    
    \caption{Non-aggregation and non-distributiveness over disjunctions.}
    \label{fig:nondist}
\end{figure}
\begin{itemize}
\item  Namely, in general,
\begin{axiom*}
    \begin{array}{rcl}
&& \not \models  \Box \causedir(a,t)\phi \vee \causedir(a,t)\psi \\
&& \hspace{8 mm}\supset \causedir(a,t)(\phi \vee \psi)
    \end{array}
\end{axiom*}

This is due to the fact that action $a$ executed after time-stamp $t$  is a direct cause of $\phi$ (likewise for $\psi$) only imposes constraints on the  truth of $\phi$ at time-stamp $t$ but not $\psi$. Hence, in case $\psi$ holds at time-stamp $t$ (see Fig.~\ref{fig:nondist}  case $A$), the direct cause of $\phi \vee \psi$ must be some other action executed before time-stamp $t$.

\item For similar reasons, 
\begin{axiom*}
    \begin{array}{rcl}
&& \not \models  \Box \causedir(a,t)(\phi \vee \psi) \supset \\
&& \hspace{8 mm} \causedir(a,t)\phi \vee \causedir(a,t)\psi
    \end{array}
\end{axiom*}
Action $a$ executed after time-stamp $t$ is a direct cause of $\phi \vee \psi$ only requires $\phi \vee \psi$ to hold ever since $t$, yet, truth of $\phi$ and $\psi$ might switch, making $a$ not a direct cause of either $\phi$ or $\psi$ (see Fig.~\ref{fig:nondist}  case $B$). Besides, we have
\end{itemize}
\begin{itemize}
\item Truth axiom (T): {\small $\models \Box \cause(a,t)\phi\supset\phi$}

It holds for the reason that achievement causation requires the effect to be actually true for the action being a cause.
\item Causes precede effects: for any action sequence $z \in \Z$,
\begin{axiom*}
    \models [z]\cause(a,t)\phi\land |z|=t'\supset t<t'
\end{axiom*}
\item Uniqueness of direct cause:
\begin{axiom*}
    \begin{array}{rcl}
&&\models \Box \causedir(a,t)\phi\land \causedir(a',t')\phi\\
&&\hspace{8 mm}{}\supset a=a'\land t=t'
    \end{array}
\end{axiom*}
\item Persistence of causes:
\begin{axiom*}
    \models \Box \cause(a,t)\phi \land \poss(b) \land [b]\phi\supset[b]\cause(a,t)\phi
\end{axiom*}

This can be extended from a single action $b$ to an arbitrary sequence $z$ as long as $\phi$ persists over $z$.

\item Transitivity of causes (in a causal chain):
\begin{axiom*}
    \begin{aligned}
        &\models \Box  \causedir(b,t_b)(\poss(a)\land[a]\phi)    \\
&\hspace{8 mm}{}\land \causedir(a,t_a) \phi \land t_a<t_b \supset \cause(b,t_b) \phi
    \end{aligned}
\end{axiom*}

That is, a direct cause of an action being a direct cause is a cause. A similar property for indirect cause holds as well though its precise formulation would introduce unnecessary complexity to the presentation.
\end{itemize}
 Note that transitivity of cause is highly debated in the philosophical literature, and counterexamples exist (e.g., fire in the basement caused the sprinkler to activate, which saved the house from burning down; if transitivity is adopted, then fire is a cause of saving the house from burning down!). However, for our case, since we only deal with achievement causation, this seems to make sense.

\section{Reasoning about Causal Knowledge}
\label{sec:regression}

Lakemeyer and Levesque \shortcite{lakemeyer2011semantics} showed that reasoning about knowledge after actions can be reduced to reasoning about knowledge of the initial state by appealing to a variant of the regression operator, which can be further reduced to first-order reasoning if the KB is given in terms of only-knowing a set of objective sentences by appealing to the representation theorem \cite{logicofkb2000}. Here we push this result further and show how these techniques can be adapted to reason about causes.
   
\paragraph{Regression}
An important task in reasoning about action is projection, which is to decide what holds after an action. More formally, given a BAT $\Sigma$ and query $[z]\phi$, decide if $\Sigma \models [z]\phi$. We want to ensure that the action sequence is executable; hence, check if $\Sigma \models \exec(z) \land [z]\phi$. Regression solves the projection problem by recursively replacing fluents in the query about one-step future with their corresponding right-hand side (RHS) of the successor state axioms, hence eliminating all $[\cdot]$ modals.
Formally, let $z$ be a sequence of action names or variables; we define $\mathfrak{R}[\Sigma,z,\psi]$:

\begin{enumerate}
    \item $\mathfrak{R}[\Sigma,z,t_1 = t_2] = (t_1 = t_2)$;

    \item $\mathfrak{R}[\Sigma,z,\neg \psi] = \neg \mathfrak{R}[\Sigma,z,\psi]$ (likewise for $\land$ and $\forall$) ;



    \item $\mathfrak{R}[\Sigma,z, [t_a]\psi] = \mathfrak{R}[\Sigma,z \cdot t_a,\psi]$;

    \item $\mathfrak{R}[\Sigma,z, \poss(t_a)] = \mathfrak{R}[\Sigma,z, \pi^a_{t_a}]$ where $\pi$ is the RHS of $\Sigma_{ap}$ (likewise for $SF(t_a)$);
    
    \item $\mathfrak{R}[\Sigma,z, F(t_1,\ldots,t_k)]$ for fluent $F$ is defined ind. on $z$:
        \begin{enumerate}
            \item $\mathfrak{R}[\Sigma,\lan \ran, F(t_1,\ldots,t_k)]=F(t_1,\ldots,t_k)$;

            \item $\mathfrak{R}[\Sigma,z \cdot t_a, F(t_1,\ldots,t_k)]=\mathfrak{R}[\Sigma, z, (\gamma_F)^{a,x_1,\ldots,x_k}_{t_a,t_1,\ldots,t_k}]$, 
            where $\gamma_F$ is the RHS of the SSA for fluent $F$;
        \end{enumerate}    
\end{enumerate}

\noindent If the context is clear, we omit $\Sigma$ and write $\mathfrak{R}[z,\psi]$ and write $\mathfrak{R}[\psi]$ for $\mathfrak{R}[\lan \ran,\psi]$. For example, to determine if the BAT $\Sigma$ in Example \ref{example:blockdomain} entails a query $[drop(B_1)]\Broken(B_1)$, the regression $\mathfrak{R}[drop(B_1),\Broken(B_1)]$ replaces $\Broken(B_1)$ with the RHS of the successor state axiom of $\Broken$ and instantiate it with the ground action $\drop(B_1)$, resulting in a formula $\Fragile(B_1) \vee \Broken(B_1)$. Namely, after the action $\drop(B_1)$, $B_1$ is broken if and only if $B_1$ is fragile or $B_1$ is already broken before the action. 

Besides, by extending $\mathfrak{R}[\Sigma,z,\psi]$ with 
an epistemic BAT $\Sigma'$, the regression operator in $\lang$, $\mathfrak{R}$ can handle knowledge as well, using a similar successor state axiom for knowledge:
\begin{axiom}
    \label{eq:ssk}
  \Box [a] \know(\phi) \equiv \left( \begin{array}{c}
 SF(a) \land \know(SF(a)\supset [a] \phi) \\\vee \neg SF(a) \land \know(\neg SF(a) \supset [a]\phi) 
  \end{array} \right)
\end{axiom}
In fact, under the semantics of knowledge, Eq.~\eqref{eq:ssk} is a property of the logic; hence, it is unnecessary to add it explicitly into the BAT. That is, we define $\mathfrak{R}[\Sigma,\Sigma', z,\psi]$ by similar rules 1--5 above and with an additional one:

\begin{enumerate}
    \setcounter{enumi}{5}
    \item $\mathfrak{R}[\Sigma,\Sigma', z, \know \psi]$ is defined inductively on $z$:
        \begin{enumerate}
            \item $\mathfrak{R}[\Sigma,\Sigma', \lan \ran, \know \psi] =  \know(\mathfrak{R}[\Sigma',\Sigma', \lan \ran, \psi])$;

            \item  $\mathfrak{R}[\Sigma,\Sigma', z \cdot t_a, \know \psi] =  \mathfrak{R}[\Sigma,\Sigma',z, \beta^{a,\phi}_{t_a,\psi}]$ where $\beta$ is the RHS of Eq.~\eqref{eq:ssk};
        \end{enumerate}
\end{enumerate}
We still write $\mathfrak{R}[z,\psi]$ for $\mathfrak{R}[\Sigma,\Sigma',z,\psi]$, if the context is clear. Hence, the regression operator $\mathfrak{R}$ can transform an arbitrary bounded basic formula into a static bounded basic formula, i.e., one without $[\cdot]$. 
\begin{theorem}[\cite{lakemeyer2011semantics}]
 Given BATs $\Sigma,\Sigma'$ and a bounded basic non-causal formula $\phi$,
 
{\small 
$\hspace{1cm}
       \Sigma \land \oknow(\Sigma') \models \phi \quad \textrm{iff} \quad
 \Sigma_0 \land \oknow(\Sigma'_0) \models \mathfrak{R}[\phi]
$
}
\end{theorem}

\paragraph{The Representation Theorem}

While the operator $\mathfrak{R}$ can eliminate all  $[\cdot]$ modals, the result might still include $\know$. To reason about knowledge, $\lang$ appeals to the representation theorem \cite{logicofkb2000} to eliminate $\know$ further. The idea is to recursively replace subjective subformulas of the form $\know \phi$ either by their truth value (wrt the KB), in case $\phi$ is a sentence, or by an objective formula that represents the known instances of $\phi$, in case it has free variables. When a formula contains a free variable, it suffices to check the entailment for a finite number of standard names, namely all those appearing in the query and the knowledge base, plus one that does not appear and serves as a representative for all unmentioned names.

Let $\phi$ be objective, and $\Sigma_0$ a finite set of objective sentences. Let $\N_{\phi,\Sigma_0}$ be the standard names occurring in $\phi \cup \Sigma_0$, $n'$ a new name that is not in $\N_{\phi,\Sigma_0}$. We define  $\res[\phi,\Sigma_0]$: 
\begin{enumerate}

    \item[1.]  if $\phi$ is a sentence,    
    {\small  $\res[\phi,\Sigma_0]= 
    \begin{cases}
        \true & \mathit{if~} \Sigma_0 \models \phi\\
        \false & \mathit{otherwise}
    \end{cases}
    $}
    \item[2.] if $\phi$ contains free variable $x$,\\    
{\small 
$
\begin{aligned}
    \res[\phi,\Sigma_0]=&
\bigvee_{n \in \N_{\phi,\Sigma_0}} \left(x=n \land \res[\phi^x_n,\Sigma_0]\right)\\ &\vee x \notin \N_{\phi,\Sigma_0} \land (\res[\phi^x_{n'},\Sigma_0])^{n'}_x
\end{aligned}
$
}

$x \notin \N_{\phi,\Sigma_0}$ means $x \neq n_1 \land \ldots x \neq n_k$ with $n_i \in \N_{\phi,\Sigma_0}$.
\end{enumerate}

Besides, to handle arbitrary static basic formulas $\phi$,  $\lang$ defines $\|\phi\|_{\Sigma_0}$ wrt an objective set of sentences $\Sigma_0$, as 
\begin{enumerate}
    \item[1.] $\|\phi\|_{\Sigma_0}= \phi$ if $\phi$ is a static objective formula; 
    \item[2.] $\|\neg\phi\|_{\Sigma_0}= \neg \|\phi\|_{\Sigma_0} $ (likewise for $\land$ and $\forall$);
     \item[3.] $\|\know \phi\|_{\Sigma_0}= \res[\|\phi\|_{\Sigma_0},\Sigma_0]$.
\end{enumerate}
Hence, the operator $\|\cdot\|_{\Sigma_0}$ recursively transforms a static subjective formula into an objective one.

\begin{theorem}[\cite{logicofkb2000}]
\label{thm:representation}
    Given a set of static objective formulas $\Sigma_0$ and a static basic non-causal formula $\phi$, 
    $ \oknow(\Sigma_0) \models  \phi ~\textrm{iff} ~ \models \|\phi\|_{\Sigma_0}.$  
\end{theorem}

Hence, reasoning about knowledge is reduced to first-order reasoning. Below we show it is possible to extend the regression operator $\mathfrak{R}$ to handle causal queries as well.

\paragraph{Regressing Causes} First, direct causes can be reduced to a non-causal formula (recall that $z(t)$ is $t$-th action in $z$).
\begin{theorem}
\label{thm:causedirtrans}
 Let $z$ be a non-empty ground action sequence, $a$ a ground action, $t$ a number s.t. $t < |z|$, and $\phi$ a bounded basic non-causal formula, we have
   \begin{axiom}
    \label{eq:causedireq}
       \models [z]\causedir(a,t) \phi
   \equiv \left(
   \begin{array}{c}
        \exec(z) \land  a=z(t+1) \\\land [z_{t}]\neg \phi \land 
   \bigwedge^{|z|}_{i=t+1}
   [z_i]\phi
   \end{array}
   \right)
   \end{axiom}
\end{theorem}
The theorem suggests that a formula about direct causes can be equivalently converted to a non-causal formula, i.e., the RHS of Eq.~\eqref{eq:causedireq}.
 The proof is direct by the semantics of $\causedir(a,t)$.  In English, after action sequence $z$, $a$ executed after time-stamp $t$ is a direct cause of $\phi$ if and only if $z$ is executable, the $t+1$-th action in $z$ is just $a$, and $\phi$ does not hold before executing $a$, and $\phi$ always holds after it. For indirect causes, a weak version of the SSA exists:
\begin{theorem}
\label{thm:causetrans}
Given a BAT $\Sigma$ and knowledge base $\oknow(\Sigma')$, let $z$ be any ground action sequence, $a,b$ two ground actions, $t$ a number s.t. $t \le |z|$, and $\phi$ a bounded basic formula,
\begin{axiom*}
    \Sigma \land \oknow(\Sigma') \models [z] \Phi,
\end{axiom*}

\noindent where $\Phi$ is the formula: {\small $\relax[b]\cause(a,t) \phi
\equiv$}

\noindent
{\small $
\left ( \begin{array}{l}
      t=|z| \land \poss(b) \land    a=b \land \neg \phi \land [b]\phi\\
  \vee t< |z| \land \poss(b) \land \phi \land [b]\phi \land \cause(a,t)\phi  \\
 \vee t < |z| \land \neg \phi \land [b]\phi \land \cause(a,t)(\poss(b)\land [b]\phi)
\end{array} \right )
$}

\end{theorem}

The theorem is a variant of Prop. 3 in \cite{0001LR25} where a more general result is proposed for the axiomatized causes in the situation calculus by quantifying over all action sequences. Yet, it requires an additional fluent to record the time-stamp in defining causes. To avoid such a fluent in our semantics of modal cause, we focus on this weak version where only ground action sequences are considered and use meta-logic notions such as $z(t),z_i$ (in Thm.~\ref{thm:causedirtrans}) and $|z|$ (in Thm.~\ref{thm:causetrans}) instead. We remark that the limitation of only considering ground action sequences is acceptable as, in practical causal settings, the action history is usually a known ground action sequence. 

Now, we expand the rules of the regression operator in $\lang$ $\mathfrak{R}[\Sigma,\Sigma',z,\psi]$ with the following to handle causal formulas:

\begin{enumerate}
    \setcounter{enumi}{6}
    \item $\mathfrak{R}[\Sigma,\Sigma',z,\causedir(a,t) \psi]$
    is defined as:
    \begin{enumerate}
        \item $\mathfrak{R}[\Sigma,\Sigma',\lan \ran,\causedir(a,t) \psi] = \false$;
        \item $\mathfrak{R}[\Sigma,\Sigma',z,\causedir(a,t) \psi] = \mathfrak{R}[\Sigma,\Sigma',\lan \ran, \Psi^{\phi}_{\psi}]$ 
        
        where $\Psi$ is the RHS of Eq.~\eqref{eq:causedireq};
    \end{enumerate}
   \item $\mathfrak{R}[\Sigma,\Sigma',z,\cause(a,t) \psi]$ is defined inductively on $z$:
    \begin{enumerate}
        \item $\mathfrak{R}[\Sigma,\Sigma',\lan \ran,\cause(a,t) \psi]=\false$;
        \item $\mathfrak{R}[\Sigma,\Sigma',z \cdot b,\cause(a,t) \psi]=
        \mathfrak{R}[\Sigma,\Sigma',z, R(\Phi)^\phi_{\psi}]
        $
        
        where $R(\Phi)$ is the  RHS of $\Phi$  in Theorem~\ref{thm:causetrans}.
    \end{enumerate}

\end{enumerate}

Again, we write $\mathfrak{R}[z,\psi]$ for $\mathfrak{R}[\Sigma,\Sigma',z,\psi]$ when the context is clear and write $\mathfrak{R}[\psi]$ for $\mathfrak{R}[\lan \ran,\psi]$. The regression operator $\mathfrak{R}$ can now iteratively eliminate both modal $\causedir$ and modal $\cause$. 

\begin{theorem}
\label{thm:regressingcause}
 Given BATs $\Sigma, \Sigma'$, and a bounded basic causal formula $\phi$ that mentioning no action variables, 
 
{\small   $\hspace{1cm}
 \Sigma \land \oknow(\Sigma') \models \phi \quad \textrm{iff} \quad
 \Sigma_0 \land \oknow(\Sigma'_0) \models \mathfrak{R}[\phi]
 $}
\end{theorem}
The proof is in the same spirit of the regression theorem in $\lang$, i.e. Thm. 5 in \cite{lakemeyer2011semantics}. Combining it with Theorem~\ref{thm:representation}, we have that
\begin{theorem}
\label{thm:regresscause}
 Given BATs $\Sigma, \Sigma'$, and a bounded basic causal formula $\phi$ that mentioning no action variables, 

{\small  $\hspace{1cm}
 \Sigma \land \oknow(\Sigma') \models \phi \quad \textrm{iff} \quad
 \Sigma_0 \models \| \mathfrak{R}[\phi]\|_{\Sigma'_0}
 $}
\end{theorem}

Namely, reasoning about causes reduces to first-order reasoning. This is impossible in the KL account due to the lack of a representation theorem there.

\begin{example}
    Consider a variant of KB $\oknow(\Sigma'')$ of the Example~\ref{example:blockdomain} where $\Sigma''= \Sigma' \cup \{\neg \Fragile(B_1)\}$. Let $\mathit{qh}$ denote $\quench$ and $\mathit{Fg}$ denote $\Fragile$ for short. It holds that    
\begin{axiom*}
    \oknow(\Sigma'') \models [\mathit{qh}(B_1)]\exists x.\know(\causedir(\mathit{qh}(B_1),0)\mathit{Fg}(x))
\end{axiom*}
    This is because after repeatedly applying $\reg[\cdot]$, 
    the formula $\reg[[\mathit{qh}(B_1)]\exists x.\know(\causedir(\mathit{qh}(B_1),0)\mathit{Fg}(x))]$ reduces to (after simplification) $\exists x.\know(\neg \mathit{Fg}(x) \land x=B_1)$, for which we apply $\|\cdot\|_{\Sigma''_0}$ wrt $\Sigma''_0$ and obtain $\true$. Namely, the formula $\|\reg[[\mathit{qh}(B_1)]\exists x.\know(\causedir(\mathit{qh}(B_1),0)\mathit{Fg}(x))]\|_{\Sigma''_0}$ is valid.    By Thm.~\ref{thm:regresscause}, the result holds. 

\end{example}

\section{Related Work \& Conclusion}

The HP cause has seen wide adaptations in many ways, including blame and responsibility \cite{chockler2004responsibility}, verification \cite{baier2021verification}, databases \cite{meliou2010causality}, and model checking \cite{chockler2008causes,beer2012explaining}. Recent adaptations include mathematical explanations \cite{halpern2023mathematical} and image classifier explanations \cite{chockler2024explaining}. Yet, compared to logical accounts, these adaptations face criticism for limited expressiveness \cite{hopkins2007causality}.

To increase expressiveness, others have expanded the HP account with more features, like temporal logic \cite{GladyshevADD025} and general forms of counterfactuals that are non-interventionist in nature \cite{DBLP:conf/ijcai/Aguilera-Ventura25}. 
Other approaches formalize actual causation from first principles. Beckers and Vennekens \shortcite{beckers2016} develop a parameterized framework in CP-logic, a probabilistic logic for causal processes, which accommodates several existing definitions and nondeterministic settings; their subsequent account combines counterfactual dependence and production \cite{BeckersV18}. Andreas and Günther \shortcite{andreas2020causation} analyze actual causation in terms of production, characterized using a strengthened Ramsey Test: after suspending judgment about a candidate cause and effect, assuming the cause should support inferring the effect, supplemented by a weak difference-making condition. From a non-counterfactual, regularity-based perspective, Bochman \shortcite{Bochman18a,Bochman18b,Bochman03} develops causal reasoning in a nonmonotonic logical framework; in particular, his account of actual causation \cite{Bochman18a} formalizes a causal version of the NESS/INUS condition \cite{Mackie65}. In contrast, our focus is on achievement causes along action histories and on explicitly representing an agent's knowledge of such causes, and its dynamics.

To sum up, in this paper, we propose an epistemic first-order modal logic for actual causality. Among other things, our account is much more elegant than existing work, which need tedious macro-expressions, reified terms, and SO formulas; putting aesthetics aside, we show how the account enables an in-depth analysis of properties of cause, e.g., properties about its interaction with effects, conjunctions, and quantifying-in, which is impossible in existing work. Lastly, we propose a novel regression mechanism to reason about causes in the logic. 

There are at least two directions of future work. One is to lift the approach to a multi-agent setting. Investigating how the notion of responsibility can be modeled likewise is also interesting.

\ifthenelse{\boolean{shortver}}{}{
\section*{Appendix}

\subsection{Proof of Theorem \ref{thm:causedirtrans}} 
\begin{theoremrestated}[Restatement of Theorem~\ref{thm:causedirtrans}]
 Let $z$ be a non-empty ground action sequence, $a$ a ground action, $t$ a number s.t. $t < |z|$, and $\phi$ a bounded basic non-causal formula, we have
   \begin{axiom}
   \begin{aligned}
       \models [z]\causedir(a,t) \phi
   \equiv & (\exec(z) \land  a=z(t+1) \\ &\land [z_{t}]\neg \phi \land 
   \bigwedge^{|z|}_{i=t+1}
   [z_i]\phi)
   \end{aligned}       
   \end{axiom}
\end{theoremrestated}

\begin{proof} Suppose $t< |z|$, for all $e,w$, $e,w \models [z]\causedir(a,t) \phi$ iff (by semantics)  1) $z(t+1), a$ are identical; 2) $e,w, \lan \ran \models \exec(z)$; 3) $e,w,z_t \models \neg \phi \land[a]\phi$; and 4) $e,w,z_i \models \phi$ for all $t<i\le |z|$. Namely, $e,w \models \exec(z) \land a = z(t+1) \land [z_t] \neg \phi \land \bigwedge^{|z|}_{i=t+1}
   [z_i]\phi$.
\end{proof}

\subsection{Proof of Theorem \ref{thm:causetrans}} 
\begin{theoremrestated}[Restatement of Theorem~\ref{thm:causetrans}]
Given a BAT $\Sigma$ and knowledge base $\oknow(\Sigma')$, let $z$ be any ground action sequence, $a,b$ two ground actions, $t$ a number s.t. $t \le |z|$, and $\phi$ a bounded basic formula,
$$
\Sigma \land \oknow(\Sigma') \models [z] \Phi,
\hspace{1cm}
$$
\noindent where $\Phi$ is the formula: {\small $\relax[b]\cause(a,t) \phi
\equiv$}

\noindent
{\small $
\left ( \begin{array}{l}
      t=|z| \land \poss(b) \land    a=b \land \neg \phi \land [b]\phi\\
  \vee t< |z| \land \poss(b) \land \phi \land [b]\phi \land \cause(a,t)\phi  \\
 \vee t < |z| \land \neg \phi \land [b]\phi \land \cause(a,t)(\poss(b)\land [b]\phi)
\end{array} \right )
$}
\end{theoremrestated}

\begin{proof}
Suppose $e,w \models \Sigma \land \oknow(\Sigma')$ and $t\le |z|$.

We only prove the ($\Rightarrow$) direction, the ($\Leftarrow$) is directly by semantics of $\cause$.

($\Rightarrow$) Suppose $e,w \models [z][b]\cause(a,t)\phi$, we show that $e,w \models [z]\mathit{RHS}_\Phi$, where $\mathit{RHS}_\Phi$ refers to the right-hand-side of $\Phi$. 
By the truth axioms, we have $e,w \models [z][b] \phi$. Depending on the relative value of $t$ and $|z|$, we have two cases.

\begin{enumerate}
    \item $t=|z|$. 
    
    In this case, $e,w \models [z][b]\cause(a,t)\phi$ iff (by semantics)
    
    $e,w \models [z][b]\causedir(a,t)\phi$ iff (By Theorem 5)
   
    $e,w \models \poss(a) \land a=b \land \neg \phi \land [b] \phi$, namely, $e,w \models [z]\mathit{RHS}_\Phi$.

    \item  $t < |z|$.

    In this case, depending on whether $e,w$ satisfies $[z]\phi$, we have two subcases.
    \begin{enumerate}
        \item $e,w \models [z]\phi$

        Since $e,w \models [z][b] \phi$, action $b$ here does not change the truth of $\phi$, hence it is irrelevant for action $a$ being a cause, namely, no in the causal chain. More formally, 

        $e,w \models [z][b] \cause(a,t) \phi$ (by semantics)
         \begin{enumerate}
             \item[1)] either $e,w \models [z][b] \causedir(a,t) \phi$
             \item[2)] or $e,w \models [z][b] \cause(a',t') \phi$ and $e,w \models [z_{t'}]\cause(a,t)(\poss(a')\land [a']\phi)$ 
         \end{enumerate}
        In case 1), by Theorem 5, we have $e,w \models \exec(z\cdot b) \land a = (z\cdot b)(t+1) \land [(z \cdot b)_t] \neg \phi \land \bigwedge^{|z \cdot b|}_{i = t+1} [z_i] \phi$.    Hence, we have $e, w \models [z] \poss(b)$. Moreover, since $t<|z|$, $(z \cdot b)(t+1) = z(t+1)$, $(z\cdot b)_t = z_t$. Hence, we have $e, w \models \exec(z) \land a = z(t+1) \land [z_t] \neg \phi \land \bigwedge^{|z|}_{i = t+1} [z_i] \phi$. By Theorem 5 again, $e,w \models [z] \causedir(a,t)\phi$. By semantics, $e,w \models [z] \cause(a,t)\phi$. In sum, $e,w,z \models t<|z| \land \poss(b) \land \phi \land [b]\phi \land \cause(a,t)\phi$, i.e. $e,w \models [z]\mathit{RHS}_\Phi$.

        In case 2), along the sequence $z \cdot b$, $a'$ executed at timestamp $t'$ will be the direct cause of $\phi$, and $a$ executed at timestamp $t$ is an indirect cause. For action $a'$, in the same vein as case 1), one can show that $a'$ executed at $t'$ will still be the direct cause of $\phi$ along the sequence of $z$; moreover, $a$ executed at timestamp $t$ is still an indirect cause, i.e. cause of $\poss(a' \land [a']\phi)$, along the sequence of $z$. To sum up, we have $e,w,z\models t< |z| \land \poss(b)  \land \phi \land [b]\phi \land \cause(a,t)\phi$, i.e. $e,w \models [z] \mathit{RHS}_\Phi$.

        \item $e,w \models [z] \neg \phi$. 

        By semantics, it is easy to check that $e,w \models [z \cdot b] \causedir(b, |z|) \phi$, namely, $b$ executed at timestamp $|z|$ is the direct cause of $\phi$. Since $t<|z|$, $e,w \models [z \cdot b] \cause(a,t) \phi$ means $a$ is an indirect cause. By semantics of $\cause$  and the uniqueness of direct cause, we have $e,w\models [z] \cause(a,t) (\poss(b) \land [b]\phi)$, hence, $e,w \models[z]\mathit{RHS}_\Phi$.
    \end{enumerate}
\end{enumerate}
This completes the proof. 
\end{proof}

\subsection{Proof of Theorem \ref{thm:regressingcause}}

The proof of Theorem \ref{thm:regressingcause} relies on the following notations and lemmas. 

Given a BAT $\Sigma$ and a world $w$, and basic action theories $\Sigma$, we define $w_\Sigma$ to be a world that interprets all the atomic formulas (the primitive formulas $\mathcal{P}_F$) identically with $w$ initially, and additionally satisfies $\Sigma$. Namely, $w_{\Sigma}$ satisfies that: 1) for all atomic formulas $F(n_1,\ldots,n_k) \in \mathcal{P}_F$, $w_{\Sigma}[F(n_1,\ldots,n_k),\lan \ran] =1$ iff $w[F(n_1,\ldots,n_k),\lan \ran] =1$; 2) $w_{\Sigma} \models \Sigma$. It can be shown that $w_\Sigma$ enjoys many properties, for example:
\begin{proposition}
\label{prop:wsigma}
    \begin{enumerate}
    \item For any $w$, $w_{\Sigma}$ exists and is unique;
    \item if $w \models \Sigma$, $w=w_{\Sigma}$;
    \item for any bounded objective $\lang$ sentence $\phi$, and $z \in \N_A^*$, $w \models \reg[z,\phi]$ iff $w_{\Sigma},z \models \phi$;

    \item for any bounded basic $\lang$ sentence $\phi$,  and $z \in \N_A^*$, $e, w \models \reg[\Sigma, \Sigma', z,\phi]$ iff $e_{\Sigma'}, w_{\Sigma},z \models \phi$, where $e_{\Sigma'} = \{w_{\Sigma'} | w \in e \}$.
\end{enumerate}
\end{proposition}
Details of the proofs of these properties can be found in \cite{lakemeyer2011semantics}. 

While the proofs of Item 1 and Item 2 are straightforward, the proof of Item 3 and 4 requires an induction on the length of $z$ with a sub-induction on the structure of $\phi$.

As a consequence of Items 1 and 2, it holds that:
\begin{proposition}
\label{prop:osigma}
    If $e \models \oknow(\Sigma_0)$, $e_{\Sigma} \models \oknow(\Sigma)$.
\end{proposition}

Now, we show that a similar property holds 
in our logic $\mathcal{CES}$, for the modal $\causedir$ and $\cause$.

\begin{lemma}
 For any bounded basic causal $\mathcal{CES}$ sentence $\phi$
 that mentions no action variables,  
 and $z \in \N_A^*$, $e, w \models \reg[\Sigma, \Sigma', z,\phi]$ iff $e_{\Sigma'}, w_{\Sigma},z \models \phi$, with $e_{\Sigma'} = \{w_{\Sigma'} | w \in e \}$.
\end{lemma}

\begin{proof}
The proof is by induction on the length of $z$ with a sub-induction on the structure of $\phi$.

For the base case $z = \lan \ran$, 
    \begin{enumerate}
            \item  $\phi:=F(n_1,\ldots,n_k)$ 
            
            By the construction of $w_{\Sigma}$, 
$e,w \models \reg[\lan \ran , F(n_1,\ldots,n_k)]$ iff $e,w \models F(n_1,\ldots,n_k)$ iff $w_{\Sigma} \models F(n_1,\ldots,n_k)$ iff  $e_{\Sigma'},w_{\Sigma} \models F(n_1,\ldots,n_k)$.

\item $\phi:= \neg \psi$

 $e, w \models \reg[\lan \ran,\neg \psi]$ iff (by Def. of $\reg$),            
             $e,w \models \neg \reg[\lan \ran,\psi]$ iff  (by semantics),             
             $e,w \nvDash \reg[\lan \ran,\psi]$ iff (by induction),             
             $e_{\Sigma'},w_{\Sigma},\lan \ran \nvDash \psi$ iff (by semantics),             
             $e_{\Sigma'},w_{\Sigma},\lan \ran \models \neg \psi$.

\item  $\phi:= \psi_1 \land \psi_2,  \phi:= \forall x. \psi, \phi:= \know \psi $ are proceeded likewise, but the case of $\know \psi$ needs to invoke Theorem 3 and Theorem 4 to eliminate $\know$ during induction. One can find details in the proof of Lemma 9 in \cite{lakemeyer2011semantics}.

\item $\phi:=\cause(a,t) \psi$ (likewise for $\causedir$)

$e, w \nvDash \reg[\lan \ran,\neg \psi]$ as by Def. $\reg[\lan \ran,\neg \psi] = \false$. Meanwhile, $e_{\Sigma'},w_{\Sigma}, \lan \ran \nvDash \cause(a,t) \psi$ for any $a,t$ and $\phi$, hence the theorem still holds.
\end{enumerate}

This concludes the base case. Now, consider the case of $z \cdot n$, which again is proved by a sub-induction on $\psi$. The proof is exactly like the sub-induction
for the base case except for $\know,\causedir$, and $\cause$ for which we have the following:

\begin{enumerate}
    \item $e_{\Sigma'}, w_{\Sigma}, z \cdot n\models \know(\psi)$ iff (by Eq.~5 of the main paper), 
    
    $e_{\Sigma'}, w_{\Sigma}, z \models \beta^a_n$, where the $\beta$ is RHS of Eq.~5, iff (by the main induction),

    $e, w \models \reg[\Sigma, \Sigma', z, \beta_n^{a}]$, iff (by definition of $\reg$),
    
    $e, w \models \reg[\Sigma, \Sigma', z \cdot n, \know(\psi)]$,

    \item $e_{\Sigma'}, w_{\Sigma}, z \cdot n\models \causedir(a,t)(\psi)$  iff (by Theorem 5),

    $e_{\Sigma'}, w_{\Sigma},\lan \ran \models \Psi^{\phi,z}_{\psi,z \cdot n}$, where $\Psi$ is the RHS of Eq.~\eqref{eq:causedireq}
iff (by the main induction),

$e,w \models \reg[\Sigma,\Sigma', \lan \ran, \Psi^{\phi,z}_{\psi,z \cdot n}]$ iff (by definition of $\reg$),

$e,w \models \reg[\Sigma,\Sigma', z \cdot n, \causedir(a,t)(\psi)] $,

\item $e_{\Sigma'}, w_{\Sigma}, z \cdot n\models \cause(a,t)(\psi)$  iff (by Theorem 6),

$e_{\Sigma'}, w_{\Sigma}, z \models R(\Phi)^{\phi,b}_{\psi,n}$, where $R(\Phi)$ is the RHS of $\Phi$ in Theorem 6, iff (by the main induction),

$e,w \models \reg[\Sigma,\Sigma', z, R(\Phi)^{\phi,b}_{\psi,n}]$ iff (by definition of $\reg$),

$e,w \models \reg[\Sigma,\Sigma', z \cdot n, \cause(a,t)(\psi)]$,
\end{enumerate}
which completes the proof.
\end{proof}

\begin{theoremrestated}[Restatement of Theorem~\ref{thm:regressingcause}]

 Given BATs $\Sigma, \Sigma'$, and a bounded basic causal formula $\phi$ that mentioning no action variables, 
 
 $\hspace{1cm}
 \Sigma \land \oknow(\Sigma') \models \phi \quad \textrm{iff} \quad
 \Sigma_0 \land \oknow(\Sigma'_0) \models \mathfrak{R}[\phi]
 $
\end{theoremrestated}
The proof is in the same spirit as the regression theorem in $\lang$, i.e., Thm. 5 in \cite{lakemeyer2011semantics}. 
\begin{proof}
($\Rightarrow$) Suppose that $\Sigma \land \oknow(\Sigma') \models \phi$ and that $e, w \models \Sigma_{0} \land \oknow(\Sigma_{0}')$. Thus $w \models \Sigma_{0}$ and, by Lemma~1, $w_\Sigma \models \Sigma$. Also, $e \models \oknow( \Sigma_{0}')$ and thus, by Prop.~\ref{prop:osigma}, $e_{\Sigma'} \models \oknow(\Sigma')$. Therefore, $e_{\Sigma'}, w_\Sigma \models \Sigma \land \oknow(\Sigma')$. By assumption, $e_{\Sigma'}, w_\Sigma \models \phi$ and, by Lemma~1, $e, w \models \reg[\phi]$.

$(\Leftarrow)$ Conversely, suppose $\Sigma_{0} \land \oknow( \Sigma_{0}') \models \reg[\phi]$ and let $e, w \models \Sigma \land \oknow(\Sigma')$. Then $w \models \Sigma_{0}$ and $e \models \oknow(\Sigma_{0}')$. Then, by assumption, $e, w \models \reg[\phi]$. Then $e_{\Sigma'}, w_\Sigma \models \phi$ by Lemma~1. By Prop.~1, $w_\Sigma = w$ and, since $e \models \oknow(\Sigma')$, $e_{\Sigma'} = e$. Therefore, $e, w \models \phi$. 
\end{proof}

\section{Detailed Derivation of Example 4}

    Consider a variant of KB $\oknow(\Sigma'')$ of the Example 1 where $\Sigma''= \Sigma' \cup \{\neg \Fragile(B_1)\}$. Let $qh$ denote $\quench$ and $Fg$ denote $\Fragile$ for short. It holds that
\begin{axiom*}
    \oknow(\Sigma'') \models [\mathit{qh}(B_1)]\exists x.\know(\causedir(\mathit{qh}(B_1),0)\mathit{Fg}(x))
\end{axiom*}

 Apply $\reg[\cdot]$ for the query\\ $[qh(B_1)]\exists x.\know(\causedir(qh(B_1),0)Fg(x))$, we have:

\noindent
{
\small
$
\begin{aligned}
&\reg[[qh(B_1)]\exists x.\know(\causedir(qh(B_1),0)Fg(x))]  && \text{(By $\reg[\cdot]$)} \\
=& \reg[qh(B_1),\exists x.\know(\causedir(qh(B_1),0)Fg(x))] &&\text{(By $\reg[\cdot]$)}\\
=&\exists x.\reg[qh(B_1),\know(\causedir(qh(B_1),0)Fg(x))] && \text{(By $\reg[\cdot]$)}\\
=&\exists x.\know( \reg[\lan \ran  ,[qh(B_1)]\causedir(qh(B_1),0)Fg(x))]&& \text{(By $\reg[\cdot]$)}\\
=&\exists x.\know( \reg[\lan \ran,\exec(qh(B_1)) \land
qh(B_1)=qh(B_1) \\ ~\qquad &
\land \neg Fg(x) \land [qh(B_1)]Fg(x)])&&\text{(*)}\\
=&\exists x.\know( \reg[\lan \ran, \neg Fg(x) \land [qh(B_1)]Fg(x)])&& \text{(By $\reg[\cdot]$)}\\
=&\exists x.\know(\neg Fg(x) \land \reg[\lan \ran,qh(B_1)]Fg(x)]) &&\text{(By $\reg[\cdot]$)}\\
=&\exists x.\know(\neg Fg(x) \land \reg[qh(B_1),Fg(x)]) &&\text{(By $\reg[\cdot]$)}\\
=&\exists x.\know(\neg Fg(x) \land x=B_1).
\end{aligned}
$
}

Step * is because $\exec(qh(B_1)) \Leftrightarrow \true$. 

Moreover, apply $\|\cdot\|_{\Sigma''_0}$ to $\exists x.\know(\neg Fg(x) \land x=B_1)$, we have that:

\noindent
{\small
$
\begin{aligned}
&\|\exists x.\know(\neg Fg(x) \land x=B_1)\|_{\Sigma''_0}  &&\text{By $\|\cdot\|_{\Sigma''_0}$}  \\
=&\exists x.\|\know(\neg Fg(x) \land x=B_1)\|_{\Sigma''_0}  && \text{By $\|\cdot\|_{\Sigma''_0}$} \\
=&\exists x. RES[\|\neg Fg(x) \land x=B_1\|_{\Sigma''_0},\Sigma''_0] &&\text{By $\|\cdot\|_{\Sigma''_0}$}\\
=&\exists x. RES[\neg Fg(x) \land x=B_1,\Sigma''_0]&&  \text{By $RES[\cdot,\Sigma''_0]$}\\
=&\exists x.x=B_1 \land RES[(\neg Fg(x) \land x=B_1)^{x}_{B_1},\Sigma''_0]
&& \text{Apply substitution}\\
=&\exists x.x=B_1 \land RES[\neg Fg(B_1) \land B_1=B_1,\Sigma''_0]
&& \text{Simplification}\\
=&\exists x.x=B_1 \land RES[\neg Fg(B_1),\Sigma''_0]
&& \text{By $RES[\cdot,\Sigma''_0]$}\\ &&&\text{and $\Sigma''_0\models \neg Fg(B_1)$}
\\
=&\exists x.x=B_1
&& \text{Simplification}\\
=&\true
\end{aligned}
$
}

That is, $\|\reg[[qh(B_1)]\exists x.\know(\causedir(qh(B_1),0)Fg(x))]\|_{\Sigma''_0}$ is valid. By Thm.8, we have \\
$\oknow(\Sigma'') \models [qh(B_1)]\exists x.\know(\causedir(qh(B_1),0)Fg(x))$.
}

\section*{Acknowledgments}
DL was supported by the National Natural Science Foundation of China (NSFC No. 62506152), the Fundamental and Interdisciplinary Disciplines Breakthrough Plan of the Ministry of Education of China (No. JYB2025XDXM118), and the ``111 Center''(No. B26023). SK was supported by the Natural Sciences and Engineering Research Council of Canada. VB was supported by a Royal Society University Research Fellowship and the UKRI QATCH programme. YL was partly supported by the Natural Sciences and Engineering Research Council of Canada, and York University.
\bibliography{aaai2027}


\end{document}